\documentclass[10pt,letterpaper]{article}
\usepackage[T1]{fontenc}
\usepackage{times}
\usepackage{mathtools,amssymb,amsthm}
\usepackage{microtype,booktabs,array,needspace}
\usepackage{geometry,titlesec,caption}
\usepackage[unicode,hidelinks,bookmarksnumbered=true]{hyperref}
\newcommand{\PaperTitle}{Score Centering Beyond The First Step}
\newcommand{\PaperAuthor}{Yu (Sid) Wang}
\newcommand{\PaperEmail}{yuwang2018@u.northwestern.edu}
\hypersetup{pdftitle={\PaperTitle},pdfauthor={\PaperAuthor}}

\titleformat{\section}{\normalfont\large\scshape\raggedright}
  {\thesection}{1em}{}
\titleformat{\subsection}{\normalfont\normalsize\scshape\raggedright}
  {\thesubsection}{1em}{}
\titleformat{\paragraph}[runin]{\normalfont\bfseries}{}{0pt}{}
\titlespacing*{\section}{0pt}{12pt plus 3pt minus 2pt}{6pt}
\titlespacing*{\subsection}{0pt}{8pt plus 2pt minus 2pt}{4pt}
\titlespacing*{\paragraph}{0pt}{2pt}{1em}
\newcommand{\E}{\mathbb{E}}
\newcommand{\Var}{\operatorname{Var}}
\newcommand{\Cov}{\operatorname{Cov}}
\newcommand{\KL}{D_{\mathrm{KL}}}
\newcommand{\pistar}{\pi_\beta^\star}
\newcommand{\tr}{^{\mathsf T}}
\newcommand{\Lhat}{\widehat L}
\newcommand{\Uhat}{\widehat U}
\newcommand{\lead}[1]{\par\noindent\textbf{#1}\enspace}
\newtheoremstyle{compact}{6pt}{5pt}{\normalfont}{}{\bfseries}{.}{.55em}{}
\theoremstyle{compact}
\newtheorem{theorem}{Theorem}
\theoremstyle{definition}
\newtheorem{definition}[theorem]{Definition}
\newcolumntype{C}[1]{>{\centering\arraybackslash}p{#1}}
\newcommand{\alglabel}[1]{\textbf{#1}}

\begin{document}
\begingroup
  \setlength{\parskip}{0pt}
  {\LARGE\scshape\raggedright\PaperTitle\par}
  \vspace{18pt}
  \renewcommand{\thefootnote}{\fnsymbol{footnote}}
  \textbf{\PaperAuthor}\footnote{\enspace Work done at Microsoft.}\\
  \href{mailto:\PaperEmail}{\PaperEmail}\par
\endgroup
\setcounter{footnote}{0}

\begin{center}
  \large\scshape Abstract
\end{center}
\begin{list}{}{\setlength{\leftmargin}{.5in}\setlength{\rightmargin}{.5in}%
  \setlength{\parsep}{5pt}\setlength{\topsep}{0pt}\setlength{\partopsep}{0pt}}
\item\relax
We recover Score Centering (SC) as gradient of the unregularized limit of a token-level objective, which (1) uses arbitrary fixed sampler, (2) requires no importance sampling, and (3) shares maximizer with the classical KL-regularized reward objective. Then we reformulate our objective as a least-squares regression problem and perform multi-steps optimization on the same batch. The first step recovers KL-regularized SC, while subsequent steps incorporate second-order information that are omitted by the first-order surrogate.

Over 800 updates on INTELLECT-2 Math, our multi-step regression method improves peak and mean accuracy by 4.30 and 5.46 percentage points over the best GRPO results, and by 2.05 and 5.25 percentage points over single-step Score Centering, respectively, at the same rollout budget.
\end{list}

\section{Introduction}

Marek and Ryabinin~\cite{sc} introduced Score Centering (SC) to remove
drift from off-policy gradients. We ask \emph{what objective gives
rise to this first-order correction, and can we improve the update without generating more rollouts?}

We construct a token-level objective $F_\beta$ whose gradient
recovers SC as $\beta\to0$. Importantly, the policy
that maximizes the classical KL-regularized reward also maximizes $F_\beta$.
Since $F_\beta$ takes expectations under a fixed sampler, its
gradient requires no importance weights.

Maximizing $F_\beta$ is indeed equivalent to
minimizing the variance of KL-adjusted rewards across next tokens given prefix. This naturally leads to a least-squares formulation. Unlike REBEL~\cite{rebel}, which performs a similar regression at the response
level, ours operates at the token level. This introduces
a practical challenge, as reward estimations at alternative tokens
require additional rollouts at every prefix. We overcome this
by deriving an equivalent surrogate loss requiring no extra rollouts.

Our training algorithm performs multiple gradient steps on this
loss using the same batch. The first step recovers a regularized
version of the score-centered update of Marek and
Ryabinin~\cite{sc}, while subsequent steps incorporate
higher order information that is lost when using the first order surrogate. We further show that the update converges to Gauss--Newton direction when we scaling the regression target properly toward $0$.






On INTELLECT-2 Math, single-step SC with $\beta=1$ already outperforms GRPO in both peak and mean accuracy over 400 and 800 updates. Our multi-step regression method further improves upon SC across all four metrics. With 15 steps per batch, peak accuracy over 800 updates increases from 79.39\% to 81.45\% and mean accuracy from 73.14\% to 78.40\%, at the same rollout budget.


\section{Deriving SC under a fixed sampler}
\label{sec:objective}
For $\beta>0$, consider the standard KL-regularized objective
and its optimal policy
\begin{equation}
 \mathcal E_\beta(\pi)=\E_{a\sim\pi}[r(a)]-\beta\KL(\pi\Vert q),
 \qquad
 \pistar(a)\coloneqq \arg \max_{\pi} E_\beta(\pi)\propto{q(a)e^{r(a)/\beta}}.
 \label{eq:gibbs}
\end{equation}
The expectation in $\mathcal E_\beta$ changes with the learner
policy $\pi$ which complicates off-policy learning. We instead seek an alternative objective that takes
expectations under a fixed sampler $\mu$ while preserving the optimal policy $\pistar$.



\subsection{Token-level policy optimization with sparse rewards}
Throughout this paper, we consider~\eqref{eq:gibbs} at the token
level. Given a prompt $x$ and a response $y$, let $h_t=(x,y_{<t})$
denote the prefix at position $t$. At each prefix, $\pi$, $q$,
and $\mu$ denote the next-token distributions of the learner,
the reference policy, and the sampler, respectively.

Although the reward $R(x,y)$ is available only at the end of
the rollout, each token $a$ at a given prefix has a well-defined expected reward
\[
 r(a)=\E\!\left[R(x,Y)\mid h_t,\,Y_t=a\right],
\]
where the expectation is over all remaining tokens possibly generated
by sampler policy. In practice, for each sampled token,
we estimate its expected reward using the terminal reward of
the original rollout. Thus a single rollout provides a Monte
Carlo estimate of the reward at every visited prefix.


\subsection{Preserving \texorpdfstring{$\pistar$}{πᵦ⋆} under a fixed sampler}

Write $\ell_\pi=\log(\pi/q)$. We introduce the following
objective in convex combination form:
\begin{equation}
 F_\beta(\pi)=
 \frac{1}{1+\beta}\underbrace{\Cov_\mu(r,\ell_\pi)}_{F_0(\pi)}
 +\frac{\beta}{1+\beta}
 \underbrace{\left[-\tfrac12\Var_\mu(\ell_\pi)\right]}_{F_\infty(\pi)}.
 \label{eq:F}
\end{equation}

\begin{theorem}\label{th:objective}
For every sampler $\mu$ and $0<\beta<\infty$, the policy $\pistar$
in~\eqref{eq:gibbs} maximizes $F_\beta$. The policy gradient is given by
\begin{equation}
 \nabla_\theta F_\beta(\pi_\theta)
 =\E_\mu\!\left[\frac{r - \beta \ell_{\pi_\theta}}{1+\beta}\cdot
             (\nabla_\theta\log\pi_\theta-\E_\mu \nabla_\theta\log\pi_\theta)\right].
 \label{eq:gradient}
\end{equation}
\end{theorem}

\begin{proof}
Using the expansion
\[
 \Var_\mu(r-\beta\ell_\pi)
 =\Var_\mu(r)-2\beta\Cov_\mu(r,\ell_\pi)+\beta^2\Var_\mu(\ell_\pi),
\]
we see that the following holds:
\begin{equation}
 F_\beta(\pi)=
 \frac{\Var_\mu(r)-\Var_\mu(r-\beta\ell_\pi)}{2\beta(1+\beta)} .
 \label{eq:square}
\end{equation}
By definition of $\pistar$ in \eqref{eq:gibbs},
\begin{equation}
 \Var_\mu(r-\beta\ell_{\pistar}) = 0.
 \label{eq:0var}
\end{equation}
Therefore $\pistar$ is a global maximizer of $F_\beta(\pi)$. Finally, when $\pi$ is parametrized by $\theta$, 
differentiating~\eqref{eq:square} immediately gives~\eqref{eq:gradient}.
\end{proof}


\subsection{Endpoints: SC (\texorpdfstring{$\beta\downarrow0$}{β ↓ 0}) and~reverse~KL~distillation~(\texorpdfstring{$\beta\uparrow+\infty$}{β → +∞})}

As $\beta\downarrow0$, the gradient in~\eqref{eq:gradient} tends to
$\E_\mu[r(s_\theta-\E_\mu s_\theta)]$, precisely the score-centered update
of Marek and Ryabinin~\cite[Eq.~5]{sc}. The unregularized case ($\beta=0$), however, has a pathological property. Consider the family $\pi_t\propto q e^{tr}$. Along this path,
\[
  F_\beta(\pi_t)=\frac{\Var_\mu(r)}{1+\beta}
                 \left(t-\frac{\beta}{2}t^2\right),
\]
$F_0$ grows linearly in $t$ so the objective continues to incentivize increasingly concentrated policies, even if the expected reward is close to maximum. As long as $\beta > 0$, the quadratic term $-\frac{\beta}{2}t^2$ is sufficient to cap the objective.

\noindent
At the other endpoint $\beta=+\infty$, the gradient becomes
$-\Cov_\mu(\nabla\log\pi_\theta,\ell_\theta)$. Especially, when $\mu = \pi_{\operatorname{sg}[\theta]}(\cdot | S)$ where $S$ is a subset of vocabulary (e.g. constrained decoding, top-k, top-p, etc),
this is exactly the standard KL loss gradient $-\nabla_\theta\KL(\pi_\theta(\cdot\mid S)\Vert q)$. We leave the details to the readers.

\section{From SC to token-level regression}
\label{sec:regression}
We now go beyond single gradient step update by \eqref{eq:gradient} as we exploit the least-squares structure of
$F_\beta$. 

\subsection{Notations}
Let $\pi_0=\pi_{\theta_0}$ be the learner at the start of a batch.
For each token $v$, define its initial adjusted reward and the change
in its log probability during training by
\[
 U_0=r-\beta\log\frac{\pi_0}{q},\qquad
 d_\theta=\log\frac{\pi_\theta}{\pi_0} .
\]
Further let $s$ and $H$ denote the gradient and Hessian of
$\log\pi_\theta$ at $\theta_0$. Define
\[
 g_\mu=\Cov_\mu(s,U_0),\qquad C_\mu=\Cov_\mu(s,s),\qquad
 D_\mu=\Cov_\mu(H,U_0).
\]


\subsection{What the first-order surrogate misses}
 As in~\cite{sc} the canonical first order surrogate for single step SC \eqref{eq:gradient} is given by
\begin{equation}
 S_\beta(\theta)=-\frac{1}{1+\beta}\Cov_\mu(U_0,d_\theta).
 \label{eq:sc-surrogate}
\end{equation}
While both $F_\beta$ and $ S_\beta$ share the same gradient at $\theta_0$, the discrepancy starts to appear in Hessians:
\begin{equation}
 \left.\nabla_\theta^2[-F_\beta(\pi_\theta)]\right|_{\theta_0}
 =\underbrace{-\frac{D_\mu}{1+\beta}}_{\nabla^2 S(\theta_0)}
   +\frac{\beta}{1+\beta}C_\mu .
 \label{eq:missing}
\end{equation}
We see that the surrogate $S_\beta$ completely misses the score covariance term $C_\mu$, which is indeed the Fisher information matrix when $\mu=\pi_0$~\cite{martens}.

\subsection{Token level pairwise regression at a common prefix}
\label{sec:estimator}

By \eqref{eq:square}, for any $0<\beta<\infty$, maximizing $F_\beta$ is equivalent to minimizing 
\begin{equation}
 L_1(\theta)
 =\frac{\Var_\mu(U_0-\beta d_\theta)}{2\beta(1+\beta)}.
 \label{eq:l1}
\end{equation}

For tokens $a$ and $b$, write $\Delta f=f(a)-f(b)$. When $a,b\sim\mu$ are independent, the identity
$\Var_\mu(f)=\tfrac12\E_{a,b}[(\Delta f)^2]$ turns $\min_\theta L_1(\theta)$
into a least-squares regression problem:
\begin{equation}
 L_1(\theta)
 =\frac{\Var_\mu( U_0-\beta d_\theta)}{2\beta(1+\beta)}
 =\frac{\beta}{4(1+\beta)}
   \E_{a,b}\!\left[\left(\Delta d_\theta-\frac{\Delta U_0}{\beta}\right)^2\right].
 \label{eq:fit}
\end{equation}
This is closely related to REBEL, where
Gao et al.~\cite[Eq.~1]{rebel} compare two \emph{complete responses}
to the same prompt. Both responses have already been generated and graded, so the
learner can evaluate their rewards and use the difference as its
regression target.

\paragraph{Our challenge} Unlike REBEL ~\cite[Eq.~1]{rebel}, regression \eqref{eq:fit} compares two \emph{next tokens} given prefix. $\Delta U_0$ requires to know the rewards of both $a,b$ but reward
is only observed at the continuation from $a$. To obtain a reward for $b$,
we would naïvely have to generate the rest starting from $b$.
Repeating this at every position is costly.
To do this for $N$ alternatives and $T$ positions, a direct implementation requires $NT$ extra continuations for each rollout.

\Needspace{9\baselineskip}
\subsection{A one-sided regression loss from a single rollout}

To resolve the challenge we employ a trick of symmetry. For two independent draws $a,b\sim\mu$ at a fixed prefix,
the scaled loss in~\eqref{eq:Lalpha} satisfies
\begin{equation}
\begin{aligned}
 4\beta(1+\beta)L_1(\theta)
 &=\E\!\left[(\Delta U_0-\beta\Delta d_\theta)^2\right]\\
 &=\beta^2\E[(\Delta d_\theta)^2]
   -2\beta\,\E[\Delta U_0\,\Delta d_\theta]
   +\E[(\Delta U_0)^2].
\end{aligned}
\label{eq:cross}
\end{equation}
The last term is fixed throughout the update. In the middle term,
interchanging $a$ and $b$ leaves their joint distribution unchanged and
reverses the sign of $\Delta d_\theta$. It follows that
\begin{equation}
 \E[\Delta U_0\,\Delta d_\theta]
 =\E[U_0(a)\Delta d_\theta]-\E[U_0(b)\Delta d_\theta]
 =2\E[U_0(a)\Delta d_\theta].
 \label{eq:symmetry}
\end{equation}
In other words, we construct a one-sided estimator using only the observed reward while preserving all derivatives of $-F_\beta$. 


\paragraph{Estimate $L_1$ in practice} Let $\widehat r$ be the observed reward and
$\Uhat_0(a)=\widehat r-\beta\log(\pi_0(a)/q(a))$.
At the same prefix draw $b_1,\ldots,b_N$ independently from $\mu$
with replacement, independently of the rollout. Substituting~\eqref{eq:symmetry} into~\eqref{eq:cross} and discarding learner-independent terms gives
\begin{equation}
 \displaystyle
 \Lhat_1(\theta)=\frac{1}{4\beta(1+\beta)N}
 \sum_{i=1}^N
 \left[2\Uhat_0(a)-\beta\big(d_\theta(a)-d_\theta(b_i)\big)\right]^2 .
 \label{eq:estimator1}
\end{equation}


\subsection{Scaling the regression target $L_1$}
\begin{definition}[Gauss--Newton]
\label{gndef}
    The Gauss--Newton approximation to $L_1$ replaces $d_{\theta_0+\delta}$
by its linearization $s\tr\delta$ in~\eqref{eq:l1} which results in the following quadratic function:
\begin{equation}
 \Gamma_0(\delta)= \Gamma_0(0) - \frac{g_\mu\tr\delta}{1+\beta}
 +\frac{\beta}{2(1 + \beta)}\delta\tr C_\mu\delta,
 \label{eq:gn}
\end{equation}
where the quadratic form is called the Gauss--Newton matrix of $L_1$ at $\theta_0$.
\end{definition}
\paragraph{Remark} The missing term in~\eqref{eq:missing} is exactly the Gauss--Newton matrix of $L_1$.

We shall extend $L_1$ to a family whose Hessian interpolates between the $\nabla^2 L_1(\theta_0)$ and the Gauss--Newton matrix. 
For $0<\alpha\leq1$, define
\begin{equation}
 L_\alpha(\theta)=
 \frac{\Var_\mu(\alpha U_0-\beta d_\theta)}{2\beta(1+\beta)} 
 \label{eq:Lalpha}
\end{equation}
Further write $\theta=\theta_0+\alpha\delta$ and normalizing $L_\alpha$, we obtain:
\begin{equation}
 \Gamma_\alpha(\delta)
 =\frac{L_\alpha(\theta_0+\alpha\delta)}{\alpha^2}.
 \label{eq:normalized}
\end{equation}

\begin{theorem}\label{th:alpha}
For all $\alpha > 0$, the second-order expansion of $\Gamma_\alpha$ at zero is
\begin{equation}
 \Gamma_\alpha(\delta)
 =\Gamma_\alpha(0)-\frac{g_\mu\tr\delta}{1+\beta}
 +\tfrac12\delta\tr Q_\alpha\delta+O(\alpha\|\delta\|^3),
 \quad Q_\alpha=\frac{\beta C_\mu-\alpha D_\mu}{1+\beta}.
 \label{eq:hess}
\end{equation}
Especially, taking $\alpha\downarrow0$ recovers Gauss--Newton approximation $\Gamma_0(\delta)$ (see Def. \ref{gndef}).

\end{theorem}

\begin{proof}
The result follows from a direct computation; we omit the details.
\end{proof}
Correspondingly, the one-sided loss \eqref{eq:estimator1} is extended to
\begin{equation}
 \boxed{\displaystyle
 \Lhat_\alpha(\theta)=\frac{1}{4\beta(1+\beta)N}
 \sum_{i=1}^N
 \left[2\alpha\Uhat_0(a)-\beta\big(d_\theta(a)-d_\theta(b_i)\big)\right]^2 .}
 \label{eq:estimator}
\end{equation}
For pure distillation loss, sending $\beta\to\infty$ gives
\begin{equation}
 \Lhat_{\alpha,\infty}(\theta)
 =\frac{1}{4N}\sum_{i=1}^N
 \left[d_\theta(a)-d_\theta(b_i)+2\alpha\log\frac{\pi_0(a)}{q(a)}\right]^2 .
 \label{eq:infty}
\end{equation}



\section{Complete training algorithm}
\label{sec:algorithm}

Each rollout batch gives us a regression problem we can solve for several
steps without generating new responses. We compute the targets once at
$\theta_0$. As the parameters change, we recompute only the learner's
prediction $d_\theta(a)-d_\theta(b_i)$ in~\eqref{eq:estimator}. In practice, since the log normalizers cancel, the prediction
can be computed directly from differences of logits.

\medskip
\noindent\begin{minipage}{\linewidth}
\setlength{\parskip}{0pt}
\renewcommand{\arraystretch}{1.15}
{\hrule height .8pt}\medskip
\noindent\alglabel{Algorithm 1}\quad Score-centered regression on one rollout batch
\medskip{\hrule height .45pt}\medskip
\begin{tabular}{@{}r@{\quad}p{\dimexpr\linewidth-2em\relax}@{}}
1. & Starting from $\theta_0$, collect a batch $B$ of responses. At each prefix,
     keep the sampled token $a$ and draw $N$ alternatives $b_i$ from the same sampler.\\[4pt]
2. & Freeze the batch, the alternatives and the targets. Let $\Lhat_{\alpha,B}$
     be the mean of~\eqref{eq:estimator} over generated tokens;
     using~\eqref{eq:infty} when $\beta=\infty$.\\[4pt]
3. & Take $K$ gradient steps with learning rate $\eta$,\\[3pt]
   & \hfil$\displaystyle\theta_{k+1}=\theta_k-\eta\nabla_\theta
       \Lhat_{\alpha,B}(\theta_k),\qquad k=0,\ldots,K-1.$\hfil\\[6pt]
4. & Use $\displaystyle\theta_{\rm new}=\theta_0+\frac{1}{\alpha}(\theta_K-\theta_0)$ 
     for the next batch\footnotemark.
\end{tabular}
\medskip{\hrule height .8pt}
\end{minipage}
\footnotetext{\enspace The $1/\alpha$ factor comes from the chain rule
$\nabla_\delta\widehat\Gamma_\alpha
=\frac{1}{\alpha}\nabla_\theta\Lhat_{\alpha,B}$.}


\subsection{Single gradient step recovers SC}

At the start of the batch, $d_{\theta_0}=0$. Differentiating the loss
for a single token in Algorithm~1 gives
\begin{equation}
 -\frac{1}{\alpha}\nabla_\theta\Lhat_\alpha(\theta_0)
 =\frac{\Uhat_0(a)}{1+\beta}
  \left(s(a)-\frac1N\sum_{i=1}^N s(b_i)\right).
 \label{eq:firststep}
\end{equation}
The average over alternatives estimates $\mathbb{E}_\mu s$, hence \eqref{eq:firststep} estimates~\eqref{eq:gradient}, independent of $\alpha$.

\subsection{More gradient steps reveal curvature}
\label{sec:multistep}

On a fixed batch $B$, write
$\widehat\Gamma_\alpha(\delta)
=\Lhat_{\alpha,B}(\theta_0+\alpha\delta)/\alpha^2$
and let $g=-\nabla\widehat\Gamma_\alpha(0)$ be the batch average
of~\eqref{eq:firststep}, independent of $\alpha$.
Setting $\delta_k=(\theta_k-\theta_0)/\alpha$ and applying
the fundamental theorem of calculus, Algorithm~1 satisfies
\begin{equation}
 \delta_{k+1}
 =\delta_k+\eta(g-\overline Q_{\alpha,k}\delta_k),
 \qquad
 \overline Q_{\alpha,k}
 =\int_0^1\nabla^2\widehat\Gamma_\alpha(t\delta_k)\,dt.
 \label{eq:iteration}
\end{equation}


Let $Q_0$ be the Gauss--Newton matrix of $\Lhat_{1,B}$ at
$\theta_0$, and $m$ be its smallest
positive eigenvalue. For $0<\eta\leq1/\lambda_{\max}(Q_0)$, unrolling from $\delta_0=0$ gives \footnote{\enspace Here we used the fact that $\eta\sum_{j=0}^K(I - \eta Q)^jg \to Q^\dagger g$ as $K\to\infty$ for $Q\succeq 0$ and $g\in\operatorname{Range}(Q)$.}
\begin{equation}
 \|\delta_K-Q_0^\dagger g\|
 \leq
 \underbrace{(1-\eta m)^K\|Q_0^\dagger g\|}_{\text{iteration error}}
 +
 \underbrace{\eta\sum_{k=0}^{K-1}
 \|(\overline Q_{\alpha,k}-Q)\delta_k\|}_{\text{nonlinear approximation error}}.
 \label{eq:gnlimit}
\end{equation}
The error can be made arbitrarily small: first choose
$\eta$ sufficiently small to satisfy the above spectral condition,
then choose $K$ sufficiently large to suppress the first term.
Finally, for fixed $\eta$ and $K$, the second term vanishes as
$\alpha\downarrow0$ by \eqref{eq:hess}. 

At $\alpha=1$, on the other hand, replacing $\overline Q_{1,k}$
with $\nabla^2\widehat\Gamma_1(0)$
turns~\eqref{eq:iteration} into an iterative solver for the Newton
system $\widehat Q_1\delta=g$. But this connection is just heuristic, since the error introduced by the Hessian replacement  cannot in general be made arbitrarily small by choosing $\eta$ and $K$ alone.


\section{Experiments on INTELLECT-2 Math}
\label{sec:experiments}

\setlength{\intextsep}{4pt}
\begin{table}[!b]
\centering
\normalsize
\setlength{\tabcolsep}{0pt}
\renewcommand{\arraystretch}{1.32}
\smallskip
\begin{tabular}{@{}p{.13\linewidth}*{3}{C{.09\linewidth}}*{4}{C{.15\linewidth}}@{}}
\toprule
 & & & & \multicolumn{2}{c}{\bfseries Best} & \multicolumn{2}{c}{\bfseries Average}\\
\cmidrule(lr){5-6}\cmidrule(lr){7-8}
Method & $K$ & $\beta$ & $\alpha$ & 20--400 & 20--800 & 20--400 & 20--800\\
\midrule
GRPO & 1 & $0$      & -- & 45.02 & 45.02 & \phantom{0}9.01 & \phantom{0}4.60\\
GRPO & 1 & $1$      & -- & 76.56 & 76.56 & 73.74 & 72.93\\
GRPO & 1 & $\infty$ & -- & 77.73 & 77.73 & 74.97 & 75.00\\
\addlinespace[3pt]
SC & 1 & $0$      & -- & 59.96 & 59.96 & 31.43 & 16.19\\
SC & 1 & $1$      & -- & \textbf{78.91} & \textbf{79.39} & \textbf{75.25} & 73.14\\
SC & 1 & $\infty$ & -- & 77.34 & 77.34 & \textbf{75.25} & \textbf{75.51}\\
\midrule
SC & 15 & $1$ & $0.1$ & 79.49 & 79.49 & 76.86 & 77.20\\
SC & 15 & $1$ & $0.5$ & 79.88 & 80.57 & 77.56 & 77.73\\
SC & 15 & $1$ & $1$   & 79.49 & \textbf{81.45} & \textbf{78.03} & \textbf{78.40}\\
SC & 15 & $\infty$ & $0.5$ & 79.20 & 79.20 & 76.76 & 76.43\\
SC & 15 & $\infty$ & $1$ & \textbf{79.98} & 79.98 & 76.83 & 76.80\\
\bottomrule
\end{tabular}
\caption{Accuracy (\%). Best per $K$ in bold. Differences use unrounded values.}
\label{tab:results}
\end{table}

\subsection{Experimental setup}
We train Qwen3-4B using Qwen3-30B-A3B-Instruct-2507 as the fixed reference policy. Marek and Ryabinin~\cite{sc}, each update starts with 16 prompts and eight responses per prompt. For binary correctness $c_j$, SC assigns symmetrized reward $\widehat r_j=2(c_j-\bar c)$ to each token, where $\bar c$ is
the prompt's mean correctness. We sample $N=64$ alternatives per prefix.

\subsection{Training and evaluation}
For $K=1$, we use~\eqref{eq:firststep} for SC and the standard
GRPO objective~\cite{grpo} with ratio clipping ($\epsilon=0.2$),
divided by $1+\beta$ to match the normalization in~\eqref{eq:F}. Both SC and GRPO use AdamW with a constant learning rate
of $10^{-5}$, $(\beta_1,\beta_2)=(0.9,0.999)$,
$\epsilon=10^{-8}$, and weight decay $0.01$.
We clip the global gradient norm to $1.0$ before each update.
Model parameters are maintained in FP32 with BF16 mixed-precision
training.

For $K=15$, we follow Algorithm~1 with $\eta=0.01$. Importantly, this eliminates the need for adaptive optimizers
such as AdamW. All 15 gradient steps reuse the same batch,
increasing computation per batch while keeping the rollout
budget unchanged.

Every 20 updates we grade eight responses per held-out question
(128 questions). We report peak and mean accuracy over the first 20 and
40 evaluations. All $\beta=\infty$ runs use top-$p$ sampling
($p=0.95$) during training and evaluation. Others use the full vocabulary.

\subsection{Main results}
With $K=1$, both SC and GRPO fall to zero accuracy by update 800 at
$\beta=0$. Combining the task reward with the reference at $\beta=1$
gives SC the best peak and mean among $K=1$ runs.

With $K=15$, pure distillation at $\alpha=1$ reaches the highest
accuracy through update 400. Fitting the full target with $\alpha=\beta=1$
gives the best mean in both windows and the highest peak through update
800, reaching $81.45\%$ at update 660.

Remarkably, with $K=15$ and $\alpha=\beta=1$, our mean
accuracy over 400 and 800 updates ($78.03\%$ and $78.40\%$,
respectively) exceeds even the highest accuracy achieved by
GRPO ($77.73\%$).

At $\beta=1$, mean accuracy consistently improves as $\alpha$
increases from $0.1$ to $1$, so the fully non-linear model
outperforms the Gauss--Newton approximation. One practical issue with Gauss--Newton approximation using \eqref{eq:normalized}
is that the $1/\alpha$ rescaling amplifies numerical errors
for small $\alpha$; we leave this for future studies.

\section{Related Work}
\label{sec:related}

\noindent\textbf{Off-policy gradients.}
PPO~\cite{ppo} uses a clipped objective to limit the incentive for large
policy changes when reusing a batch.
GRPO~\cite{grpo} retains this clipping and estimates advantages from
rewards within a group of responses to the same prompt.
Marek and Ryabinin~\cite{sc} center the score under the sampler at each
prefix to cancel drift from training--inference mismatch.

\lead{Extensions of SC.}
Han and Hu~\cite{han} show that estimating the covariance between reward
and the importance-weighted score restores invariance to constant reward
shifts even when the importance ratios are clipped.
For sequence-level importance weights, R.~Zhang~\cite{seqsc} centers each
weighted token score by subtracting its conditional mean given the prefix.
To limit how far the learner moves from a stale sampler, Bai et al.~\cite{rsc}
add a KL penalty between their next-token distributions.

\lead{Eliminating unknown normalizers.}
Direct Preference Optimization~\cite{dpo} compares policy-to-reference
log ratios for two responses to the same prompt, so the prompt-dependent
normalizer cancels.
In variational inference, Richter et al.~\cite{vargrad} eliminate the
log normalizer by taking the variance of a log density ratio under a
fixed auxiliary distribution.

\lead{Token-level learning from terminal rewards.}
In Bellman Policy Optimization, Song et al.~\cite{bpo} use the Bellman
equations to express policy mirror descent as a trajectory-level objective
that requires no value estimates at intermediate prefixes. In KLPO, Y.~Zhang~\cite{klpo} derives an unbiased estimator of the negative gradient of a token-level regression loss by weighting sampler-centered scores with the terminal reward minus a scaled log-probability ratio.

\lead{Second-order policy optimization.}
Furmston et al.~\cite{furmston} derive two Gauss--Newton methods by
dropping different terms from the Hessian of expected return.
Kakade~\cite{kakade} defines the natural policy gradient using the
policy's Fisher information matrix.
Martens~\cite{martens} identifies conditions under which the Fisher
matrix coincides with the generalized Gauss--Newton matrix.
Agarwal et al.~\cite{agarwal} characterize the natural policy gradient direction through least-squares regression of the advantage on the policy score.
For pairs of on-policy responses, Gao et al.~\cite{rebel} recover the same direction through a minimum-norm Gauss–Newton step on REBEL's population loss under on-policy sampling.

\begingroup
\small
\renewcommand{\refname}{References}
\pdfbookmark[1]{References}{references}

\endgroup

\end{document}